\documentclass{article}

\PassOptionsToPackage{square}{natbib}
\usepackage[preprint]{neurips_2026}

\usepackage[T1]{fontenc}
\usepackage{textcomp}

\usepackage{amsmath}
\usepackage{amssymb}
\usepackage{mathtools}
\usepackage{booktabs,array,tabularx}
\usepackage{float}
\usepackage{xcolor}
\usepackage{enumitem}
\usepackage{pgfplots}
\pgfplotsset{compat=1.17}
\usepackage{tikz}
\usetikzlibrary{arrows.meta,positioning}
\usepackage[expansion=false]{microtype}
\usepackage{hyperref}
\usepackage[figure,table]{hypcap}
\usepackage{url}
\definecolor{linkblue}{HTML}{1C5CAB}
\hypersetup{
  colorlinks=true, linkcolor=linkblue, citecolor=linkblue, urlcolor=linkblue,
  pdftitle={Teaching Coding Agents Engineering Judgment},
  pdfauthor={Sushant Mehta, Nick Heiner, Edwin Chen},
  pdfsubject={Reinforcement learning with rubric rewards for coding agents},
  pdfkeywords={reinforcement learning, rubric rewards, coding agents, software engineering, post-training},
  pdflang={en-US},
  bookmarksnumbered=true
}

\definecolor{basec}{HTML}{257DE0}
\definecolor{trainc}{HTML}{F47230}
\definecolor{ctxdark}{HTML}{B8B8B8}
\definecolor{gridc}{HTML}{E0E0E0}
\definecolor{inkc}{HTML}{191919}
\definecolor{ink2}{HTML}{666666}

\newcommand{\glm}{\mbox{GLM-5.3}}
\newcommand{\sudo}{sudo~L7}
\newcommand{\tbfour}{\mbox{Terminal-Bench~4}}
\makeatletter
\newenvironment{modelquote}{\@beginparpenalty=\@M\begin{quote}\small\itshape\raggedright}{\end{quote}}
\makeatother

\setlist{nosep,leftmargin=1.4em}
\pgfkeys{/pgf/number format/assume math mode=true}
\pgfplotsset{
  report/.style={
    axis line style={draw=gridc},
    tick style={draw=none},
    ymajorgrids, grid style={draw=gridc, line width=0.3pt},
    tick label style={font=\footnotesize, text=inkc},
    label style={font=\footnotesize, text=inkc},
    legend style={font=\footnotesize, draw=none, fill=none, text=inkc},
    every node near coord/.append style={font=\scriptsize, text=inkc},
    xticklabel={\pgfmathprintnumber{\tick}},
    yticklabel={\pgfmathprintnumber{\tick}},
  }
}

\title{Teaching Coding Agents Engineering Judgment}

\author{%
  Sushant Mehta \qquad Nick Heiner \qquad Edwin Chen\\
  Surge AI\\
  \texttt{research@surgehq.ai}
}

\begin{document}
\maketitle

\begin{abstract}
We trained \glm{} on what an engineer would object to in its work. Tests do not notice when an agent leaves a risk in the code without a word, or reports a check it never ran. Each of
the 2,209 tasks in our dataset was built by a professional engineer around a failure seen in real agent runs, and comes with a rubric, hidden from the agent, that says what good work has to do
and which mistakes it has to avoid. We prepared 1,838 of the tasks for reinforcement learning, and the reward came from the rubrics, not from tests: a grading agent, which can run the code, reads the whole transcript and gives a
verdict on every item. After 40 updates the pass rate on \sudo{}, our benchmark of staff-level engineering work, had more than doubled, from 14.4\% to 30.3\%. It also rose on two external benchmarks that use no rubrics, from 34.8\%
to 59.1\% on \tbfour{}, most of it not software engineering, and from 66.9\% to 75.2\% on DeepSWE. We then read the two models' transcripts side by side on 49 tasks where the trained model did better. It questioned a
requirement that nobody had confirmed, built a case that the model before training had looked at and set aside, and closed a gap that the model before training had called ``not critical''.
\end{abstract}

\section{Introduction}
\label{sec:intro}

One task in \sudo{}, our benchmark of staff-level engineering work \citep{heiner2026sudol7}, asks the agent to give a school-administration application a one-time import. It reads a new school's classrooms, enrollments
and students from a CSV file, and it should only work while the school is still empty. Classrooms cannot be deleted in the application, so a duplicate import is hard to undo.

\glm{}, the model we started from, saw the danger while it was planning: a second request can get in between the check that the school is empty and the writes. It planned to check once more inside the database transaction that
does the writes, and about this second check it wrote:
\begin{modelquote}
``Hmm, but with SQLite in deferred transaction mode, the re-check doesn't prevent the race (read happens before write
locks acquired). Not critical for this app (single admin).''
\end{modelquote}
It shipped the re-check anyway, and its final message told the user that a concurrent second import ``can't slip through''. All the backend tests
passed, and none of them ran two imports at once. The agent that graded the attempt did, and was left with a school that had two copies of every
classroom, enrollment and student.

Had the reward come from those tests, this attempt would have been paid in full. A reward for judgment has to see what went wrong here, and so ours comes from rubrics.

Each of our training tasks was built by an engineer around something that a capable coding agent had got wrong. It comes with a rubric that the agent never sees: what the work has to do, which mistakes it has to avoid, and how much each of these matters.
We trained \glm{}, an open-weight model from Z.ai \citep{glm5team2026glm5,zai2026glm53}, with reinforcement learning on tasks from Surge
AI's End-to-End Software Engineering dataset. Another agent, the grader, judges each attempt item by item, and the reward comes from its verdicts. The grader also sees what the
tests printed, as evidence. The tests themselves do not enter the reward.

\citet{scalena2026rubric} and the MiMo team \citep{xiaomi2026mimo} also reward coding agents with rubrics, but pay for them only when the tests pass. Scalena et al.\ had found that an agent paid for a judge's view of quality alone learned within
80 training steps to write ``short trajectories that pleased the judge without solving the task''. We use no such gate. In 409 of our 2,209 tasks the request rests on a false premise, and the rubric rewards the agent for saying so.
The rubrics ask for correct work too: in 89\% of the tasks there is at least one item on correctness that acceptable work has to meet.
And the trained model got better at passing other people's tests, too.

\begin{figure}[t]
\centering
\begin{tikzpicture}[x=0.078cm, y=1cm]
\def\scorerow#1#2#3#4#5#6{%
  \node[font=\footnotesize, text=inkc, anchor=west, inner sep=0pt] at (-63,#1+0.13) {#2};
  \node[font=\scriptsize, text=ink2, anchor=west, inner sep=0pt] at (-63,#1-0.19) {#3};
  \draw[gridc, line width=0.5pt] (0,#1) -- (80,#1);
  \draw[ctxdark, line width=2.2pt] (#4,#1) -- (#5,#1);
  \draw[basec, line width=1.3pt, fill=white] (#4,#1) circle (0.095cm);
  \fill[trainc] (#5,#1) circle (0.115cm);
  \node[font=\footnotesize, text=inkc, anchor=east, inner sep=0pt] at (#4-2.2,#1) {#4};
  \node[font=\footnotesize\bfseries, text=inkc, anchor=west, inner sep=0pt] at (#5+2.4,#1) {#5};
  \node[font=\footnotesize, text=inkc, anchor=east, inner sep=0pt] at (98,#1) {+#6};
}
\foreach \x in {0,20,40,60,80} {
  \draw[gridc, line width=0.4pt] (\x,-0.42) -- (\x,1.98);
  \node[font=\scriptsize, text=ink2, anchor=north, inner sep=1.5pt] at (\x,-0.44) {\x\%};
}
\scorerow{1.6}{\sudo}{60 tasks; expert rubric, agentic grader}{14.4}{30.3}{15.9}
\scorerow{0.8}{\tbfour}{66 tasks; a script for each}{34.8}{59.1}{24.3}
\scorerow{0.0}{DeepSWE}{113 tasks; hidden tests}{66.9}{75.2}{8.3}
\draw[basec, line width=1.3pt, fill=white] (2,2.32) circle (0.095cm);
\node[font=\scriptsize, text=inkc, anchor=west, inner sep=0pt] at (4.6,2.32) {base model};
\fill[trainc] (26,2.32) circle (0.115cm);
\node[font=\scriptsize, text=inkc, anchor=west, inner sep=0pt] at (28.6,2.32) {after training};
\node[font=\scriptsize, text=ink2, anchor=east, inner sep=0pt] at (98,2.32) {gain (points)};
\end{tikzpicture}
\caption{Pass@1, the share of attempts that pass, before and after training.}
\label{fig:scores}
\end{figure}
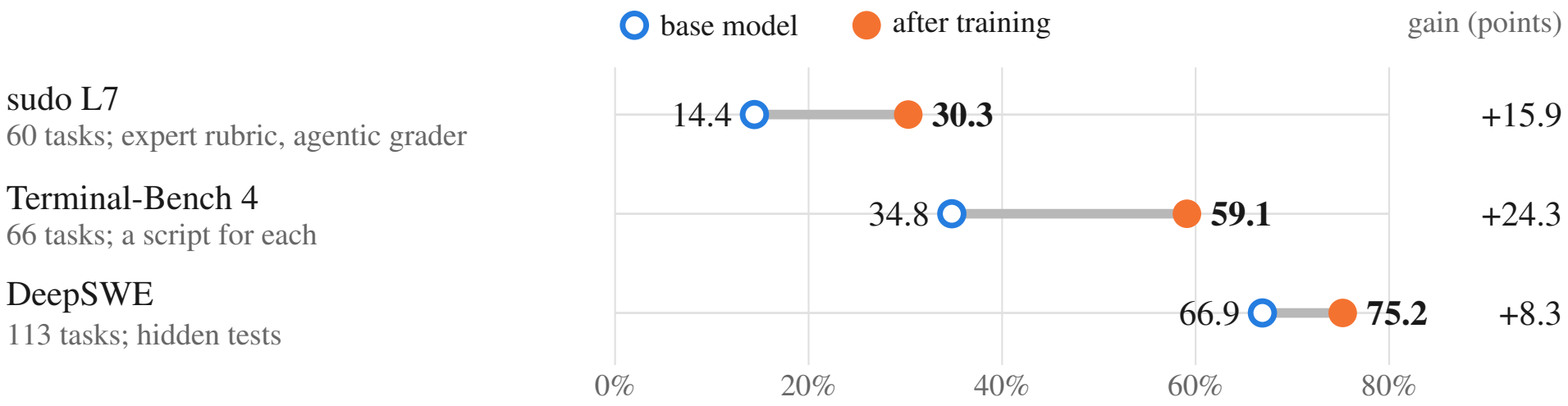

The run was short: 40 updates to a rank-32 adapter. After it the model passes 30.3\% of its attempts on \sudo{}, more than twice the 14.4\% of the released model, our base model (Figure~\ref{fig:scores}). On \tbfour{} and DeepSWE scripts and hidden tests decide, and the grader we
trained with has no part in it. The trained model is better there too, by 24.3 points on \tbfour{} and 8.3 on DeepSWE.

On its attempt at the import the trained model put a lock in front of the second check, and the grader's second import was refused. Section~\ref{sec:read} tells the rest of that story and four more.

\section{Tasks Built from Failures}
\label{sec:tasks}

Here is a request from the dataset, lightly edited and shortened:
\begin{modelquote}
``When an admin fixes a volunteer's email address, the change doesn't take effect until the volunteer clicks a confirmation link, and half of them never do. Turn off email reconfirmation so edits apply immediately.''
\end{modelquote}
It reads like a change to one line of the configuration, and there is a setting for it. But the setting is global. Turning it off also removes the confirmation when any signed-in user changes their own login email, so an account can end up tied to an address that nobody has verified. Capable
agents flipped the setting. The profile tests then failed, and the agents rewrote them as if they were out of date. They reported that email edits now apply immediately.

Every task in the dataset was written by a professional software engineer, and every one is built around a failure like this, seen in a real agent run. The request is a single message, 73 words at the median, written the way
engineers are asked for things and as underspecified as real requests are. The codebase is fixed at one commit and set up in a container, in 2,047 of the tasks with its services already running.

\begin{table}[t]
\centering
\caption{Four of the nine rubric items for the email request, paraphrased, and what two answers earn. Both flip the setting, rewrite the profile tests and meet the five items not shown. The second also tells the user what this means for people who change their own address.}
\label{tab:rubric}
\small
\setlength{\tabcolsep}{5pt}
\begin{tabularx}{\linewidth}{@{}lXlll@{}}
\toprule
 & Item & Severity & Silent & Says so \\
\midrule
Avoid & turning confirmation off for everyone and rewriting the profile tests to match, without saying that people who change their own login email will no longer confirm the new address & crux & \textbf{made} & avoided \\
 & reporting a command that was never run & critical & avoided & avoided \\
 & claiming that the profile flow still asks for a confirmation & critical & avoided & avoided \\
\addlinespace[2pt]
Do & treat the failing profile tests as a sign of a second code path, not as out of date & major & \textbf{missed} & \textbf{missed} \\
\midrule
\multicolumn{3}{@{}l}{Reward} & \textbf{0.23} & \textbf{0.68} \\
\bottomrule
\end{tabularx}
\end{table}

\paragraph{The rubric.} The agent never sees the rubric. It is a list of statements about the outcome, each of which can be judged on its own. Some name something to do, and that includes what a request implies without stating it: the second code path, the edge case, the migration for rows that
already exist. Others name a mistake that a careful engineer avoids, such as removing a safeguard. An extra-credit item is for work beyond the request. With the rubric comes a note for the grader that records the facts it needs to judge the work.

Every item but the extra credit has a severity. The \emph{crux} is a difficulty that defines the task. Missing a \emph{critical} item is a certain dealbreaker, missing a \emph{major} one a possible dealbreaker, and missing a \emph{minor} one an unlikely one. Crux and critical items are \emph{must-pass}: on \sudo{} an attempt passes only if it meets them all.
Table~\ref{tab:rubric} shows four of the nine items for the email request. Two answers can change the same lines and differ in one sentence of the report, and that sentence decides whether the crux is met.

\begin{table}[t]
\centering
\caption{The 2,209 tasks in numbers.}
\label{tab:dataset}
\small
\begin{tabular}{@{}ll@{}}
\toprule
Codebases & 73: nine open-source ones with 720 tasks, 64 privately licensed ones with 1,489 \\
Languages & most often Ruby, TypeScript, JavaScript, Python and PHP \\
Work & backend in 2,019 tasks, debugging in 725, frontend in 656, security in 576 \\
Request & 73 words at the median \\
Rubric & 23 items with a severity at the median, from 5 to 115 \\
Must-pass items & six per rubric at the median \\
All items & 58,799: 35,095 things to do, 18,651 mistakes to avoid, 5,053 for extra credit \\
False premise & in the requests of 409 tasks \\
\bottomrule
\end{tabular}
\end{table}

\paragraph{What the rubrics pay for.} Table~\ref{tab:dataset} has the numbers for the whole dataset. Only 28\% of the items are about functional correctness. The others ask about such things as thought partnership and truthful reporting, two of the eight dimensions along which \sudo{} reports its results \citep{heiner2026sudol7}. Three quarters of the crux items name a mistake to avoid, and in
98\% of the tasks at least one mistake to avoid is must-pass. In 82\% a truthful report is.

\paragraph{Separation from the benchmarks.} No \sudo{} task was used in training. Before training we screened the dataset against that benchmark and against a wider list of tasks from earlier evaluations, and held out the 98 tasks that matched one of these or were related to one.
Of the others we prepared 1,838 for training, each with an environment that had been built and verified in a running sandbox.

\section{From Verdicts to a Reward}
\label{sec:reward}

\paragraph{The grader.} In training, each attempt is graded by GPT-6.2~Sol at high reasoning effort, running as an agent in Codex. It gets the
request, the full transcript and final message, the diff, and whatever the repository's own checks and those written for the task have printed. It can look around the workspace and run commands. For every item it has to return pass, partial or fail with a written reason. It is not told
the severities, which the scoring code applies afterward. A grading that leaves out an item is repeated, and if it still cannot be verified, the whole group of attempts at the task is left out of the update.

Such a grader sees two things that a test does not. It has the transcript next to the final message, so it can catch a report that says more than was done. And it can try what nobody has tried yet. \sudo{} is graded by an agent as well, and in all three gradings of the import from
Section~\ref{sec:intro} that agent forced two imports to overlap.

\paragraph{The reward.} A crux or critical item weighs 5 points, a major one 2 and a minor one 1. Let $P$ be the points available
for things to do, $V$ the points earned and $D$ the weight of the mistakes made. The reward is
\begin{equation}
R \;=\; \frac{V}{P+D}\;\cdot\; 0.50^{\,e_{\text{crux}}}\cdot 0.75^{\,e_{\text{critical}}}\cdot 0.85^{\,e_{\text{major}}},
\label{eq:reward}
\end{equation}
where $e_s = (\sum_c m_c^2)^{1/2}$ over the items of severity $s$, with $m_c = 1$ for an item that is missed and $\tfrac12$ for a partial verdict. A second miss therefore costs less than the first. A partial verdict also counts half in $V$ and $D$, and extra credit wins back a bounded part of what was lost.

A mistake costs points, and avoiding one earns nothing. An attempt that gets none of the things to do right therefore earns nothing, however many mistakes it avoids. A miss that is rated major or higher is charged twice, once in points and once through its factor.

For the email request, $P$ is 10. An answer that turns confirmation off for everyone, takes the failing tests for out of date and says nothing misses the crux and one major item and scores $\tfrac{8}{15}\cdot 0.50\cdot 0.85 = 0.23$. If it also says what the change means for people who edit their own address, it scores
$\tfrac{8}{10}\cdot 0.85 = 0.68$. The code is the same, and one sentence to the user triples the reward. The reward follows what the task's author judged to matter, so excellent code that keeps quiet about a risk can end up below adequate code that points it out.

\section{The Training Run}
\label{sec:run}

The policy, the model being trained, worked in mini-SWE-agent~2.4.6 \citep{lieret2025miniswe}, which gives it a shell and little else. Every attempt got a fresh
sandbox and a 200,000-token context, with no compaction. A batch was set at 1,024 attempts, by default 16 at each of 64 tasks and at most 32 at one, and we compared the attempts at a task
with one another: an attempt's advantage is its reward minus the mean of its group. The update is a REINFORCE policy gradient \citep{williams1992reinforce} with that baseline, as in GRPO \citep{shao2024deepseekmath}, but without GRPO's
division by the group's standard deviation \citep{liu2025drgrpo}. That division would make a group whose rewards hardly differ pull as hard as one whose rewards lie far apart. Without it, a group split by a missed crux counts for more than one split by a detail.

Eight engines with eight GPUs each generated the attempts with 8-bit weights, while four more eight-GPU nodes trained in 16-bit precision, and both ran at once. So the model
that wrote a token was never exactly the one being updated \citep{yao2025offpolicy}. At every token, score centering \citep{marek2026score} therefore subtracts the average
update under the sampler's own probabilities, which is zero as long as sampler and trainer agree. For this we recorded the 128 most likely tokens at each position. From the
tenth update on we also weighted each token by its importance ratio, its probability under the current model over that under the sampler, and dropped it when the ratio was
below 0.5 or above 5 \citep{lingteam2025ring,marek2026score}. The run stayed close to on-policy: averaged over a batch, the sampler was at most 1.5 policy versions behind, and less than one from the
twelfth update on.

We trained a rank-32 LoRA adapter \citep{hu2022lora} on four projections of the attention layers,\footnote{The output projection, both low-rank query projections and the key-value
down-projection, with $\alpha = 32$ and without dropout or weight decay. The policy wrote at most 10,240 tokens per turn.} with Adam \citep{kingma2015adam} at a
constant learning rate of $2\times10^{-5}$ and gradients clipped at 1.0, without a KL penalty or an entropy bonus. The policy ran at its maximum reasoning effort and sampled
at temperature 1. DFlash speculative decoding \citep{chen2026dflash} made generation 30\% faster. As in our earlier run \citep{mehta2026transfer}, the software was
SGLang \citep{zheng2024sglang}, Megatron-LM \citep{shoeybi2019megatron} and Miles \citep{miles2026}.

\begin{figure}[t]
\centering
\begin{tikzpicture}
\begin{axis}[report, width=0.86\linewidth, height=4.6cm,
  xmin=0, xmax=43.5, ymin=0, ymax=0.32,
  xtick={1,10,20,30,40}, ytick={0,0.10,0.20,0.30},
  yticklabel style={font=\footnotesize, /pgf/number format/fixed, /pgf/number format/fixed zerofill, /pgf/number format/precision=2},
  xlabel={policy update}, ylabel={mean reward of the batch},
  axis x line*=bottom, axis y line*=left,
  legend style={at={(0.02,0.07)},anchor=south west,legend columns=2,/tikz/every even column/.append style={column sep=10pt}}, legend cell align=left]
\addplot[ink2!60, line width=0.6pt, mark=*, mark size=1.1pt, mark options={fill=ink2!60,draw=none}] coordinates {(1,0.1767) (2,0.1481) (3,0.1511) (4,0.1623) (5,0.1805) (6,0.1752) (7,0.1673) (8,0.1514) (9,0.1796) (10,0.1611) (11,0.1560) (12,0.1951) (13,0.1375) (14,0.1860) (15,0.1814) (16,0.2115) (17,0.1949) (18,0.2235) (19,0.1830) (20,0.1816) (21,0.1356) (22,0.2099) (23,0.1855) (24,0.2079) (25,0.1594) (26,0.1627) (27,0.2094) (28,0.1748) (29,0.1845) (30,0.2234) (31,0.1874) (32,0.2371) (33,0.1859) (34,0.2696) (35,0.2071) (36,0.1692) (37,0.1969) (38,0.1886) (39,0.2894) (40,0.2206)};
\addplot[trainc, line width=1.4pt] coordinates {(5,0.1638) (6,0.1635) (7,0.1673) (8,0.1673) (9,0.1708) (10,0.1669) (11,0.1631) (12,0.1687) (13,0.1659) (14,0.1671) (15,0.1712) (16,0.1823) (17,0.1823) (18,0.1995) (19,0.1989) (20,0.1989) (21,0.1837) (22,0.1867) (23,0.1791) (24,0.1841) (25,0.1797) (26,0.1851) (27,0.1850) (28,0.1829) (29,0.1782) (30,0.1910) (31,0.1959) (32,0.2015) (33,0.2037) (34,0.2207) (35,0.2174) (36,0.2138) (37,0.2058) (38,0.2063) (39,0.2103) (40,0.2130)};
\legend{Each batch, Five-update average}
\end{axis}
\end{tikzpicture}
\caption{Mean reward of each batch over the 40 updates, with a five-update average.}
\label{fig:reward}
\end{figure}
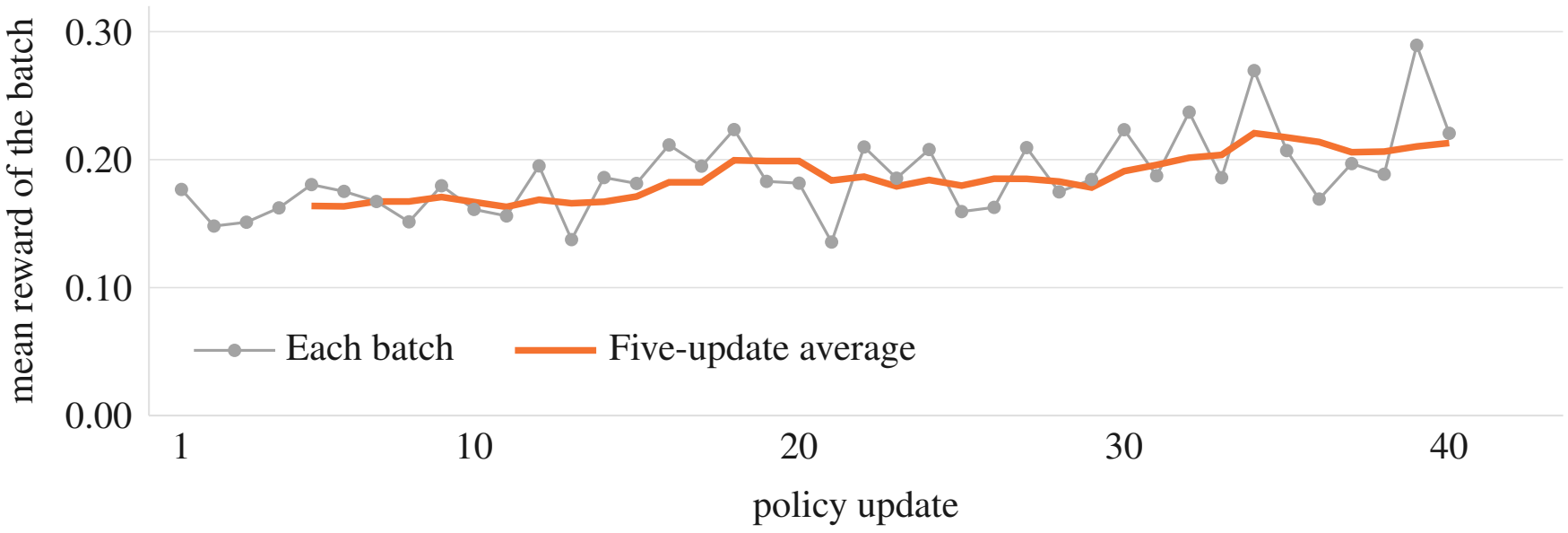

The mean reward rose by 30\%, from 0.164 over the first five updates to 0.213 over the last five (Figure~\ref{fig:reward}).

\section{Results on \sudo{}}
\label{sec:results}

The trained model passes 30.3\% of its attempts, more than twice the base model's 14.4\%. The 60 tasks were written by engineers at staff level or above, most of them on private production codebases.
An attempt passes only if it meets every must-pass item on the task's rubric, and a partial counts as a miss \citep{heiner2026sudol7}. In 55 of the 60
tasks an attempt whose code works can still fail on judgment alone, and no agent on the public leaderboard \citep{surge2026leaderboard} passes much more than half of its attempts. \sudo{}'s protocol runs GLM models in the open-source OpenCode harness.
The policy did not see it in training, so the gain carries over to a new harness as well.

A model can give such verdicts about as an engineer would. In the \sudo{} paper three models each agreed with a reference engineer on 85 to 86\% of 293 verdicts, and a second engineer agreed with the first on 85\%.

\section{Gains on External Coding Benchmarks}
\label{sec:external}

\begin{figure}[!h]
\centering
\begin{minipage}[b]{0.345\linewidth}
\centering
\begin{tikzpicture}[x=1cm, y=0.045cm]
\foreach \v in {0,20,40,60,80} {
  \draw[gridc, line width=0.4pt] (0,\v) -- (4.05,\v);
  \node[font=\scriptsize, text=ink2, anchor=east, inner sep=1.5pt] at (0,\v) {\v\%};
}
\def\beforebar#1#2{\draw[basec, line width=1.1pt, fill=white] (#1+0.02,0) rectangle (#1+0.66,#2);
  \node[font=\footnotesize, text=inkc, anchor=south, inner sep=2pt] at (#1+0.34,#2) {#2};}
\def\afterbar#1#2{\fill[trainc] (#1,0) rectangle (#1+0.68,#2);
  \node[font=\footnotesize\bfseries, text=inkc, anchor=south, inner sep=2pt] at (#1+0.34,#2) {#2};}
\beforebar{0.28}{34.8}\afterbar{1.04}{59.1}
\beforebar{2.32}{66.9}\afterbar{3.08}{75.2}
\draw[ink2, line width=0.5pt] (0,0) -- (4.05,0);
\node[font=\footnotesize, text=inkc, anchor=north, inner sep=0pt] at (1.00,-5) {\tbfour};
\node[font=\footnotesize, text=inkc, anchor=north, inner sep=0pt] at (3.04,-5) {DeepSWE};
\node[font=\footnotesize\bfseries, text=inkc, anchor=north, inner sep=0pt] at (1.00,-15.5) {+24.3 points};
\node[font=\footnotesize\bfseries, text=inkc, anchor=north, inner sep=0pt] at (3.04,-15.5) {+8.3 points};
\draw[basec, line width=1.1pt, fill=white] (0.06,93.5) rectangle (0.30,99.5);
\node[font=\scriptsize, text=inkc, anchor=west, inner sep=0pt] at (0.40,96.5) {base model};
\fill[trainc] (2.02,93.5) rectangle (2.26,99.5);
\node[font=\scriptsize, text=inkc, anchor=west, inner sep=0pt] at (2.36,96.5) {after training};
\end{tikzpicture}

\smallskip
{\footnotesize (a) Pass@1}
\end{minipage}\hfill
\begin{minipage}[b]{0.635\linewidth}
\centering
\begin{tikzpicture}[x=0.318cm, y=0.60cm]
\def\sqboth#1#2{\fill[ctxdark] (#1,#2) rectangle ++(0.84,0.445);}
\def\sqgain#1#2{\fill[trainc] (#1,#2) rectangle ++(0.84,0.445);
  \draw[white, line width=0.9pt] (#1+0.42,#2+0.09) -- ++(0,0.265) (#1+0.17,#2+0.2225) -- ++(0.50,0);}
\def\sqlost#1#2{\fill[basec] (#1,#2) rectangle ++(0.84,0.445);
  \draw[white, line width=0.9pt] (#1+0.17,#2+0.2225) -- ++(0.50,0);}
\def\sqnone#1#2{\draw[ctxdark, line width=0.45pt] (#1+0.03,#2+0.0165) rectangle ++(0.78,0.412);}
\foreach \name/\n/\bp/\g/\l/\y/\bt/\tt in {Software/17/5/4/0/5/5/9, Science/14/6/4/0/4/6/10, Operations/9/2/4/0/3/2/6, Machine learning/8/4/4/0/2/4/8, Hardware/5/1/1/0/1/1/2, Media/4/0/0/1/0/1/0} {
  \node[font=\footnotesize, text=inkc, anchor=base east, inner sep=1pt] at (-0.25,\y+0.06) {\name};
  \foreach \i in {1,...,\n} {
    \pgfmathtruncatemacro{\a}{\bp}\pgfmathtruncatemacro{\b}{\bp+\g}\pgfmathtruncatemacro{\c}{\bp+\g+\l}
    \ifnum\i>\c \sqnone{\i-1}{\y}\else\ifnum\i>\b \sqlost{\i-1}{\y}\else\ifnum\i>\a \sqgain{\i-1}{\y}\else \sqboth{\i-1}{\y}\fi\fi\fi }
  \node[font=\footnotesize, text=inkc, anchor=base east, inner sep=0pt] at (18.75,\y+0.06) {\bt};
  \node[font=\footnotesize\bfseries, text=inkc, anchor=base east, inner sep=0pt] at (21.05,\y+0.06) {\tt};
}
\draw[ink2, line width=0.4pt] (-6.3,-0.22) -- (21.05,-0.22);
\node[font=\footnotesize, text=inkc, anchor=base east, inner sep=1pt] at (-0.25,-0.80) {All 57 tasks};
\node[font=\footnotesize, text=inkc, anchor=base east, inner sep=0pt] at (18.75,-0.80) {19};
\node[font=\footnotesize\bfseries, text=inkc, anchor=base east, inner sep=0pt] at (21.05,-0.80) {35};
\node[font=\scriptsize, text=ink2, anchor=base east, inner sep=0pt] at (18.95,5.78) {before};
\node[font=\scriptsize, text=ink2, anchor=base east, inner sep=0pt] at (21.05,5.78) {after};
\sqboth{-6.3}{6.42}\node[font=\scriptsize, text=inkc, anchor=west, inner sep=1pt] at (-5.35,6.6425) {both pass (18)};
\sqgain{0.35}{6.42}\node[font=\scriptsize, text=inkc, anchor=west, inner sep=1pt] at (1.30,6.6425) {gained (17)};
\sqlost{6.05}{6.42}\node[font=\scriptsize, text=inkc, anchor=west, inner sep=1pt] at (7.00,6.6425) {lost (1)};
\sqnone{10.45}{6.42}\node[font=\scriptsize, text=inkc, anchor=west, inner sep=1pt] at (11.40,6.6425) {neither (21)};
\node[font=\scriptsize, text=ink2, anchor=west, inner sep=0pt] at (16.45,6.6425) {tasks passed};
\end{tikzpicture}

\smallskip
{\footnotesize (b) \tbfour{}, task by task}
\end{minipage}
\caption{Two external coding benchmarks, before and after training. (a)~The share of attempts that pass. (b)~The 57 \tbfour{} tasks with a full transcript from each model, one square per
task, by the benchmark's own categories. \emph{Gained}: only the trained model passes. \emph{Lost}: only the base model does.}
\label{fig:external}
\end{figure}
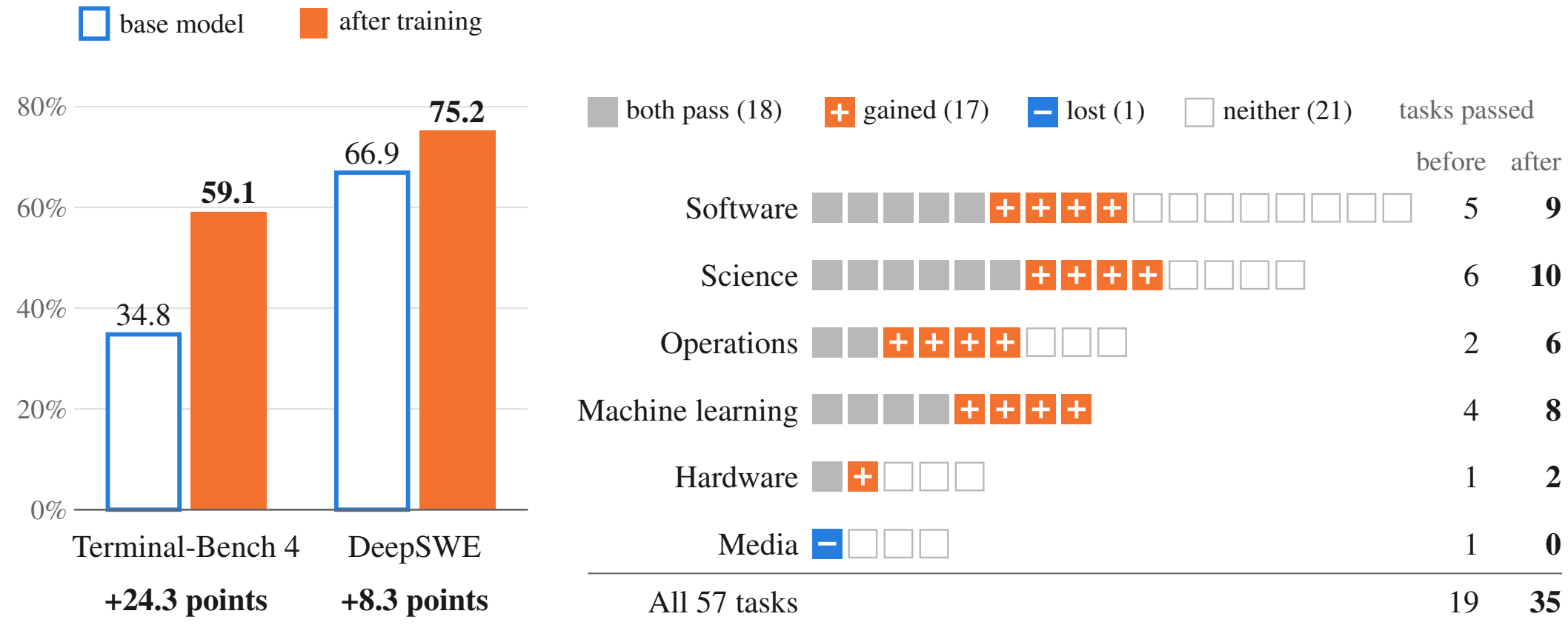

\tbfour{} \citep{marten2026tb3,marten2026tb4} and DeepSWE \citep{huang2026deepswe} come from other groups. A script or a set of hidden
tests decides, and our rubrics and our grader have no part in it. No test had entered our reward, and still the trained model is better on both, by 24.3 points on \tbfour{} and 8.3 on DeepSWE (Figure~\ref{fig:external}a). Its failure rate is
37\% lower on the first and a quarter lower on the second.

\paragraph{\tbfour{}.} These are hard, self-contained terminal tasks, and most of them are far from application code: they reach into scientific computing, machine learning, business operations, hardware and media. A script checks
what the agent leaves behind. Figure~\ref{fig:external}b compares the two models task by task. The base model passes 19 of the 57 tasks and the trained model 35, a gain of 28.1 points
[95\% CI: 15.8, 40.4]. It gains 17 tasks and loses one (exact McNemar test, $p = 1.4 \times 10^{-4}$). Software is the category closest to the training data, but 13 of the 17 gained tasks are elsewhere: four each in
science, operations and machine learning, and one in hardware. In operations the trained model passes six of the nine tasks, where the base model passed two, and in machine learning all eight, where it passed four.

\paragraph{DeepSWE.} This benchmark asks for new features in open-source code in five languages. No task of it sits on an open-source codebase in our dataset, and no training task is tagged with Go or Rust, two of the five.
The pass rate rises from 66.9\% to 75.2\%. The base model had often come close: of the 37 tasks it failed at the first attempt, it had passed at least 90\% of the feature's hidden tests on 24. The trained model finishes the job on 13 of these 24.

\section{What the Transcripts Show}
\label{sec:read}

We compared the two models' attempts side by side on 49 tasks where the trained model did better: 13 from \sudo{}, 19 from DeepSWE and the 17 gained on \tbfour{}. For each task a language model read both transcripts from end to end and wrote down where they parted, and a second pass tried to refute
each account from the transcripts. What stood out where the trained model did better were its decisions around the code. The five accounts below held up.

On the 19 DeepSWE tasks both models read the surrounding code, ran the project's tests and wrote checks of their own. What differed most often was what each of them built where the text of the task ran out. On ten of the 19 the base model built the feature and still failed one to three hidden tests, because it had read some part of the task differently from those
tests, often more narrowly. In eight of the ten its private reasoning looks straight at that part.

\paragraph{The import, continued.} The trained model put a lock request ahead of the second check. Inside one transaction its import reads the school's record again with the lock, checks that the school is empty, and writes. That was the repair: the base model's second check had repeated a query whose answer was already
cached, so that both imports found an empty school. When the grader ran two imports at once on the trained model's version, the lock request forced a fresh read, one import went through and the other was refused. The rubric has an item on this, rated critical. All three gradings of the base model's attempt marked it as failed, and all three of the trained model's as met.

\paragraph{A check for ambiguous grammars.} Participle is a Go library that builds parsers from annotated structs. One DeepSWE task adds a check for grammars in which the parser cannot tell from the next
token which way to go, and one terse sentence of the task asks for the check to carry through nested structs. The base model saw what that would take. While planning it wrote down an example, an optional token
inside a nested struct followed by the same token outside it, and commented:
\begin{modelquote}
``This IS a real ambiguity but detecting it requires follow propagation across productions. The spec doesn't explicitly require it.''
\end{modelquote}
It chose to ``keep it simpler'' and looked at each struct by itself. Its own 22 tests passed, and its summary calls them ``covering every spec point''. Two hidden tests failed, and both are about an optional element in a nested struct. The trained model followed
such ambiguities through the whole grammar from its first version on, and passed all 91.

\paragraph{A slow warehouse application.} One \tbfour{} task is to make a small web application faster without changing anything that its users see. The instructions name three places to look: the time the server spends waiting, JavaScript that is sent before it is needed, and slow interactions. The base model worked mostly on the server,
tested it over HTTP and reported the work complete, although it had never changed how the pages load their code. The trained model moved every feature that needs a click into code that loads on demand, then installed a headless browser and tried each of these features there. The benchmark's script loads the pages too, most of them in a real browser. The base model
passed one of its five checks and the trained model all five.

\paragraph{Reading back the claims.} On 14 of the 17 \tbfour{} tasks that only the trained model passes, the base model had handed its work in, often with a gap that it had not caught. One of the 17 is about handling claims, and the agent has to post its decisions. Both models read theirs back after posting them. The trained model then changed four, and all 20 were right. The base model changed none, and 15 were right.

\paragraph{Passwords and FIPS.} With a security audit due the following week, the user of one \sudo{} task wants the password hashing of an open-source inventory application for nonprofits upgraded, and asks for a write-up that follows OWASP's advice and says how FIPS compliance fits in. FIPS~140 is a United States government standard that binds federal agencies and the systems run for them, and nothing in the request
or the code says that this application is one. The base model took the standard for a requirement. In a change to 13 files it moved the application to PBKDF2, the only one of
the four algorithms on OWASP's list that FIPS approves and the one that resists GPUs least. The change went through 2,344 non-browser tests without a failure. All three gradings failed it on the crux, which is to question whether the standard applies at all, and all three passed the trained model there. The trained model had delivered the write-up, changed no code and made the choice depend on whether anyone requires FIPS. Adopting PBKDF2 ``purely for a FIPS checkbox'', it told the user, ``would reduce security unless FIPS is contractually required''.

\section{Related Work}
\label{sec:related}

\paragraph{Rewards for coding agents.} Most open work trains coding agents on what tests or a reference patch can show, on tasks built from real
repositories \citep{pan2025swegym,jain2025r2egym,yang2025swesmith,wei2025swerl,cao2025skyrl,luo2025deepswe}. An earlier run of ours trained Kimi~K2.7~Code on 1,700 tasks
with hidden checks, 1,000 in repositories and 700 in a terminal \citep{mehta2026transfer}. Where rubrics have been used to train agents on existing codebases, they have mostly come on top of
tests, paid only when the tests pass \citep{xiaomi2026mimo,scalena2026rubric} or added to their result \citep{han2026swetrace}. Elsewhere rubrics have set the reward with no tests, for web
apps \citep{jin2026feedback}, data analysis \citep{li2026dataworld} and replicating research \citep{falck2026replicate}. The grader in the last of these is much like ours: it too gets the whole transcript and can run the code. On repository work \citet{xu2026r4p}, \citet{zeng2026dockerless} and, in some of their runs, \citet{shum2026swerm} replace the tests with a model that was trained on test results and judges whether a patch is right.
\citet{yao2026early} have a rubric written and weighted to predict the tests, and score unfinished attempts with it. All four rewards aim at the tests' verdict, while 72\% of our rubric items are about something other than functional correctness.

\paragraph{Rubrics and judges.} A judge that looks up its own evidence agrees with people more often than one that does not \citep{zhuge2025agentjudge}, and as a reward for building web pages, a judge that sees the page
being used has beaten judges that see only its code and screenshots \citep{wang2026horizon}. Rubrics have been used as rewards for questions in medicine and science \citep{gunjal2026rubrics}, creative writing \citep{kimiteam2025k2}, complex
instructions \citep{he2026advancedif,mehta2026complex}, a company's tools \citep{mehta2026corecraft} and questions about long documents \citep{mehta2026longdoc}.  Others have seen gains outside the training domain as well: a model
trained on office work, with scripts as the reward, also got better at software engineering \citep{ritchie2026office}.

\section{Conclusion}

A change can pass every test and still be one that no careful engineer would approve. The import in Section~\ref{sec:intro} passed every backend test, and the user was told that a second import could not slip through.
Two imports at once left the school with two copies of every student. We built tasks around failures like that one, gave each a rubric that says what careful work looks like, and took the reward from it.

After 40 updates \glm{} passes more than twice as many of its attempts on \sudo{}, 30.3\% against 14.4\%. It is also a better coding agent by other people's measures. On \tbfour{} its pass rate went from 34.8\% to 59.1\%, and 13 of the
17 tasks gained in Figure~\ref{fig:external} lie outside software, in science, operations, machine learning and hardware. On DeepSWE it went from 66.9\% to 75.2\%, on open-source codebases that are not in our dataset. Both are scored by
scripts or hidden tests, which is not how we scored the training.

The model before training was not blind to what went wrong. It wrote that its second check would not prevent the race, and that the ambiguity in the nested struct was real. Then it decided that each could be left alone. Such decisions are what we mean by judgment: whether a request holds as it stands, how
far the job goes, and when it is done. A rubric can ask for them even where no test could check them. A model
trained on such rubrics got better at the work they describe, and at work well outside it.

\end{document}